\pdfoutput=1

\PassOptionsToPackage{capitalize}{cleveref}   
\documentclass[twocolumn]{sharpa}

\usepackage{amsmath,amssymb}

\usepackage{xspace}
\newcommand{\ours}{\textbf{GrimoDex}\xspace}

\newcommand{\accScore}{86.4}
\newcommand{\accSR}{80.3}
\newcommand{\accLSCR}{91.6}
\newcommand{\accEff}{0.904}

\newcommand{\bestScore}{79.0}        
\newcommand{\bestEffOther}{0.985}
\newcommand{\trainedDropEqui}{14.7} 
\newcommand{\trainedDrop}{9.7} 
\newcommand{\nLead}{14}
\newcommand{\nTie}{2}

\title{%
  \texorpdfstring{%
    \mbox{%
      \raisebox{\dimexpr 0.35em-\height/2\relax}[1.3em]{%
        \includegraphics[height=3.5em]{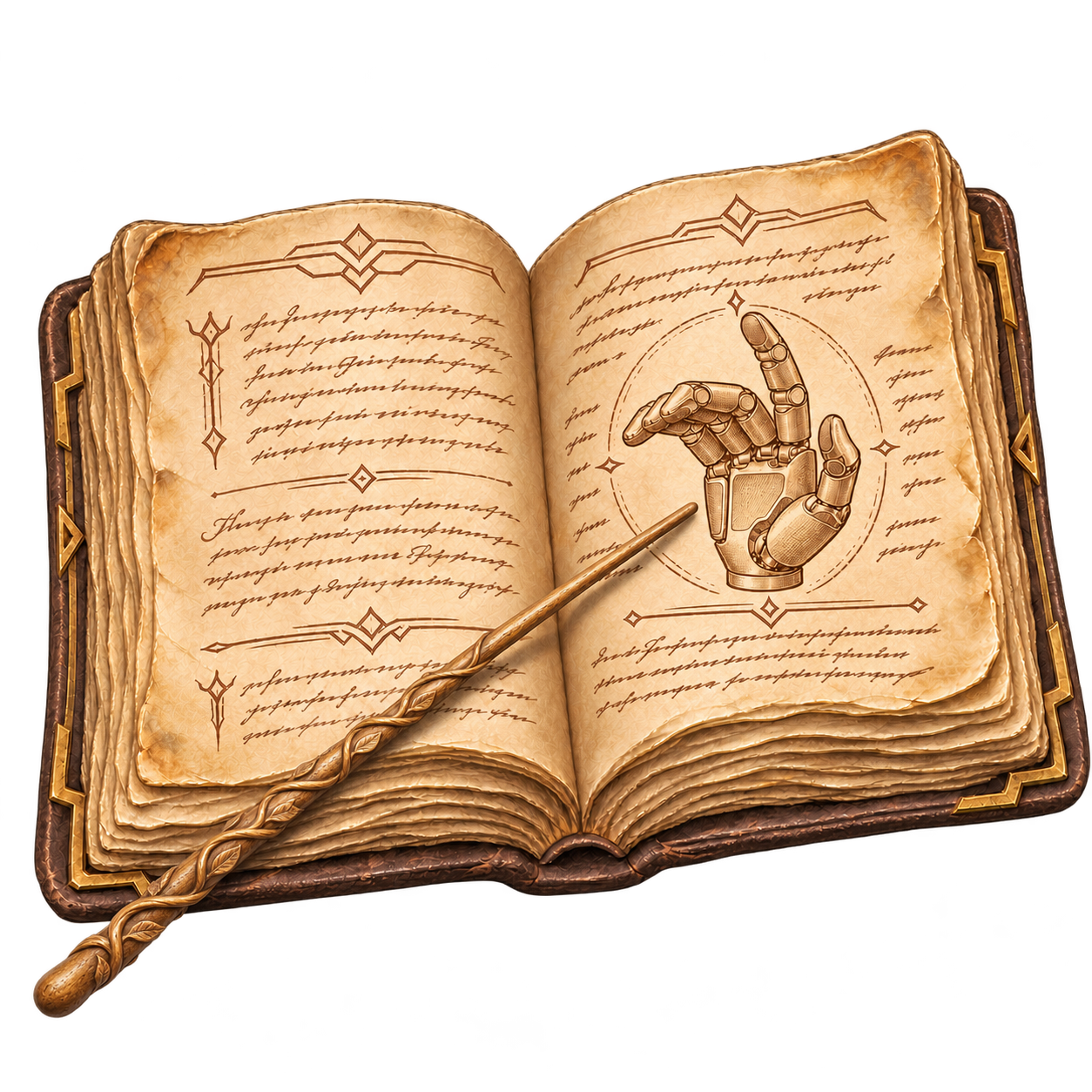}%
      }%
      \enspace GrimoDex:%
    }\\
    How Far Can Robot-Use Agents Reach in Cross-Embodiment Dexterous Manipulation?%
  }{GrimoDex: How Far Can Robot-Use Agents Reach in Cross-Embodiment Dexterous Manipulation?}%
}

\author[1,\ddagger]{Wenhui~Huang}
\author[1,2]{Tianyu~Li}
\author[1]{Yuman~Gao}
\author[1,2]{Daoyuan~Zhu}
\author[2,\dagger]{Jianfei~Yang}
\affiliation[1]{Sharpa Robotics}
\affiliation[2]{Nanyang Technological University}

\contribution[\ddagger]{Project Lead}
\contribution[\dagger]{Corresponding author}

\metadata[Project page]{\url{https://oscarhuangwind.github.io/GrimoDex/}}

\renewcommand{\titlelogowidth}{2.8cm}\renewcommand{\titlelogoraise}{-16.7pt}

\abstract{Recent work has shown that robot-use agents (RUA) can develop policies for gripper-based manipulation through online exploration and recursive self-improvement (RSI). Yet it remains unclear how far RUA can reach in dexterous manipulation across embodiments. A central challenge is that coordinating multiple fingers for stable manipulation requires physical knowledge of each dexterous hand, which varies across embodiments, and inference of contact states that vision alone cannot reliably reveal. To bridge this gap, we present \ours{}, a physically grounded RUA framework for cross-embodiment dexterous manipulation that follows the code-as-policy (CaP) paradigm. Our key idea is to guide exploration across embodiments with physical knowledge while leveraging tactile feedback to refine policies. \ours{} combines this knowledge with object-agnostic gestures and robot-agnostic primitives to discover object-centric grasps and accumulate reusable skills across tasks. At test time, the resulting policies run as standalone programs without demonstrations or language model calls. Across all 26 contact-rich bimanual tasks and 12 arm--hand configurations in Bench2Dex, \ours achieves the state-of-the-art success rate of \accSR\%, outperforming all the existing vision-language-action models, world action models, and RUA on the leaderboard. Our primary aim, however, is to understand what determines this performance. By tracing policy revisions across trials and conducting targeted ablations, we derive four insights into what enables and limits RUA in dexterous manipulation. At this early stage of RUA research, we hope our findings guide efforts to scale dexterous manipulation for agentic robots with fewer human demonstrations and that our programs can in turn generate demonstrations for cross-embodiment policy learning.}

\begin{document}

\maketitle

\section{Introduction}\label{sec:intro}

\begin{figure*}[t]
  \centering
  \includegraphics[width=0.95\textwidth]{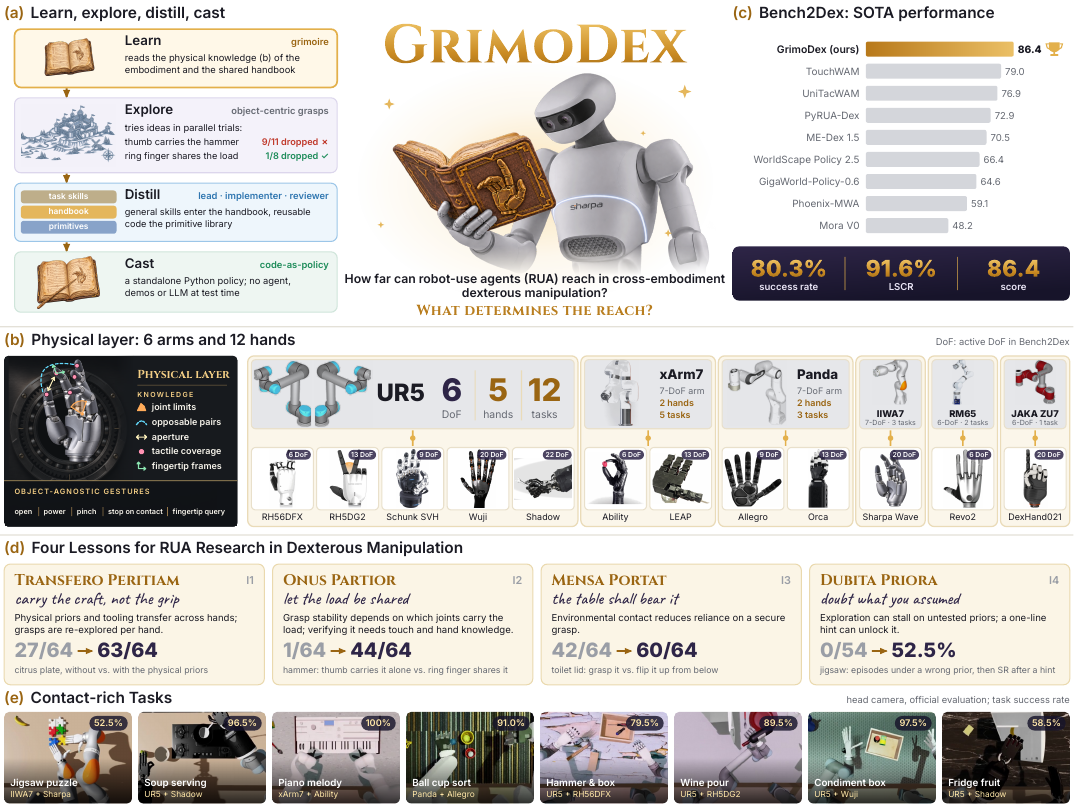}
  \caption{\textbf{Overview of GrimoDex.} We ask how far code-as-policy can reach for cross-embodiment dexterous manipulation, and what determines the reach. (a) The agent learns the physical facts of the embodiment and a handbook, finds object-centric grasps through exploration, distills general skills into the handbook and reusable code into a primitive library, and casts a frozen, standalone Python policy that runs without agents, demonstrations, or LLMs at test time. (b) The physical layer spans 6 arms and 12 hands, each described by its physical knowledge, together with a shared vocabulary of object-agnostic gestures. (c) On Bench2Dex, GrimoDex reaches SOTA performance with 80.3\% success rate, 91.6\% LSCR, and a score of 86.4. (d) Four key insights from the agent's records. (e) Concrete instances evaluated on contact-rich tasks.}
  \label{fig:teaser}
\end{figure*}

Recent advances in multimodal LLMs and code generation have enabled robot-use agents (RUA) to operate robots through their sensing and control interfaces~\citep{isola-rua,openrua}. Through online exploration, these agents can leverage feedback from robot trials to improve both manipulation policies and the harnesses framework~\citep{robofoundry}. One way for RUA to translate reasoning into robot behavior is through code-as-policy (CaP), where the agent expresses its decisions as an executable program~\citep{cap}. After a failed grasp, for example, an agent can inspect the rollout, refine the approach motion, and test the revised program on a new layout. In gripper-based manipulation, coding agents have used this loop to refine control programs and reuse the resulting skills on new tasks~\citep{cap-x}. These works raise a question for robot manipulation. A program can specify the steps of a task while leaving unresolved which fingers should support an object, when to release it, or how to tell whether a grasp will hold. How much of this contact strategy can an RUA discover through its own trials and policy revisions?

Answering this question is even more challenging for high-DOF dexterous hands than for grippers. A typical parallel-jaw gripper closes along a single axis, whereas a multi-fingered hand requires the policy to determine how the fingers and palm will support an object as it moves. A grasp that works on one hand may not carry over to another. A ladle may sit securely enough to lift, yet swing within the grasp when the wrist tilts. If the handle is occluded, tactile feedback may help the agent identify which contacts gave way. Yet when the load-bearing contacts fall outside the tactile pads, interpreting the grasp requires additional knowledge of the hand. Early efforts illustrate these challenges. Although GPT-6 Astra could correct task targets in gripper-based manipulation, it struggled to coordinate finger contacts during direct in-hand control~\citep{astra-explore}, and policies written by coding agents were least reliable on tasks requiring continuous control of force and slip~\citep{pyrua-dex}. These results leave open \textit{how far RUA can reach in dexterous manipulation across embodiments and what determines where they succeed or fail.}

To address this question, we propose \ours{} (\Cref{fig:teaser}), a physically grounded RUA framework for cross-embodiment dexterous manipulation. The name pairs \emph{grimoire} and \emph{dexterity}, evoking a spellbook of physical knowledge and reusable skills that agentic robots draw on to ``cast'' policies into action. Three design premises guide \ours{}. (i)~A fixed policy can adapt its actions to a new layout by measuring the scene anew. The \emph{information boundary} gives the agent access to its task, role, permissions, and a handbook of skills and robot capabilities. In each episode, the policy must calibrate its cameras and estimate the workspace from its own observations. (ii)~What an agent learns on one task can be useful on another, even when the grasp changes. The \emph{skill interface} retains task-specific skills in the task's memory and records skills approved for cross-task reuse in the same handbook. Reusable code extends the shared library of robot-agnostic primitives. (iii)~Physical knowledge can guide the exploration of dexterous manipulation policies, while tactile feedback helps the agent assess and refine them. A \emph{physical layer} supplies physical knowledge derived from the robotic arm and dexterous hand, together with a common vocabulary of object-agnostic gestures. The agent draws on these resources to develop object-centric grasps suited to the hand, the object, and its intended use. Following the CaP paradigm, the resulting program serves as a standalone policy that runs without further calls to the coding agent. Together, these design choices let us trace what the policy inherits from the robot model or earlier tasks, what the agent discovers during exploration, and what the policy measures anew at execution time.

We evaluate \ours on Bench2Dex, which comprises 26 contact-rich bimanual tasks across 12 arm--hand configurations~\citep{b2dex}. Each task is evaluated under four categories that vary task geometry, visual conditions, both, or neither. \ours achieves an aggregate score of \accScore{} and a success rate of \accSR\%, both the highest on the Bench2Dex leaderboard. To understand what determines the reach of RUA in dexterous manipulation, we trace the trials and revisions that shaped these policies and complement this analysis with targeted ablations. Together, these results yield four insights. 
\begin{itemize}
    \item Insight 1.~\emph{Cross-hand transfer.} Knowledge and tooling transfer more readily across hands than object-centric grasps.

    \item  Insight 2.~\emph{Grasp stability and verification.} Under position control, grasp stability depends on how the hand supports the load. To verify that the intended grasp has been established, a policy can combine tactile feedback with knowledge of the hand.

    \item Insight 3.~\emph{Environmental support.} Environmental contact can reduce reliance on a secure grasp. A surface can bear an object's weight during repositioning, and a fixture can constrain its motion.

    \item Insight 4.~\emph{Exploration priors.} Exploration can stall when an untested assumption narrows the set of strategies an agent tries. A brief hint can redirect exploration and lead the agent to discover a strategy that the hint itself does not specify.
\end{itemize}

Beyond the benchmark, \ours{} points to a different way to scale dexterous manipulation for agentic robots. As a physically grounded RUA framework, \ours{} develops and tests policies without requiring demonstrations for every new hand, leaving behind programs and a shared handbook that others can read, audit, and reuse. The resulting programs could in turn generate demonstrations for cross-embodiment policy learning.

\section{Related Work}\label{sec:related_work}

\subsection{Robot-use Agents and Code-as-Policy}

Recent work on robot-use agents (RUA) has explored both the development of executable policies and direct robot control~\citep{isola-rua,openrua}. Through embodied recursive self-improvement (RSI), agents can use experience from robot trials to guide subsequent rounds of development, refining both the policy and the surrounding harness~\citep{aspire,enpire}. CaP makes this loop concrete by expressing behavior as executable programs generated by language models~\citep{cap}. CaP-X replaces one-shot generation with coding agents that revise control programs from execution feedback and reuse the resulting skills on new tasks~\citep{cap-x}, and Voyager showed that an agent can grow a library of verified, reusable code skills across tasks~\citep{voyager}. GPT-6 Astra has also been used directly as a gripper policy, choosing motion targets without a pretrained motor policy~\citep{astra-as-policy}. These systems act through grippers or high-level game actions, where contact reduces to a gripper opening width or a single command. In \ours{}, we extend CaP to dexterous hands and investigate how far RUA can reach in dexterous manipulation across embodiments and what determines their success or failure.

\subsection{Cross-embodiment dexterous manipulation}
Used directly as a policy, GPT-6 Astra struggles to coordinate finger contacts during in-hand control, where task-specific learned controllers remain more reliable~\citep{astra-explore}. Coding agents have also compiled exploration into standalone programs for dexterous tasks~\citep{rax,dexjoco,pyrua-dex}, raising the question of which contact strategies carry over across hands and which must be rediscovered for each hand and task. Learning-based approaches instead seek a representation shared across hands, abstracting away embodiment differences so that a single policy can transfer~\citep{crossdex}. On Bench2Dex~\citep{b2dex}, the strongest learning-based entries are visuomotor policies trained on its demonstrations. \ours instead provides the agent with physical knowledge derived from each embodiment and a shared vocabulary of gestures.

\subsection{Grasp stability and environmental constraints}

Grasp stability has been studied extensively through analytical models of contact forces, joint torques, and passive mechanical responses to external disturbances~\citep{passive-grasp-stability}. Complementary work on tactile sensing has investigated how robots assess and maintain grasp stability during execution. Visuo-tactile models have been used to predict the outcome of grasp adjustments and guide regrasping~\citep{calandra-more-than-a-feeling}, while tactile slip detection enables multifingered hands to respond to changes in load~\citep{slip-detection-grasp-stabilization}. More recently, a controlled study of dexterous grasping in clutter found that fingertip tactile measurements and external wrench estimates provide complementary information, with the largest improvements over vision alone observed in confined environments~\citep{when-does-touch-matter}.

A separate line of work exploits environmental constraints to simplify manipulation. Studies of extrinsic dexterity have demonstrated how gravity, external contacts, and arm motion can facilitate in-hand manipulation~\citep{external-force}. This principle has informed both grasp acquisition and regrasping, from exploiting hand compliance and table edges to grasp flat objects~\citep{environmental-constraints-edge-grasps} to planning sequences of external pushes that reposition an object within the grasp~\citep{stable-prehensile-pushing}. We examine how these principles emerge through agentic exploration and how coding agents incorporate them into executable policies across embodiments.

\begin{figure*}[t]
  \centering
  \includegraphics[width=\textwidth]{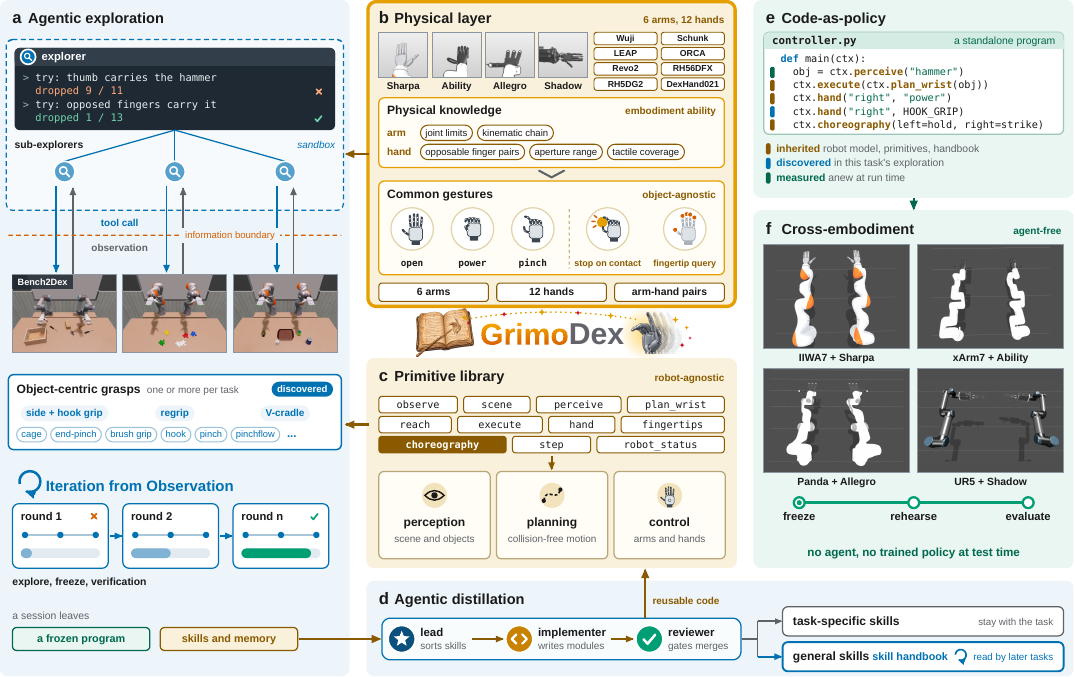}
  \caption{\textbf{The \ours framework.}
  \textbf{(a)}~Agentic exploration: agents explore each task, refine their policy over rounds of trial and observation, discovering object-centric grasps along the way.
  \textbf{(b)}~Physical layer: embodiment facts and object-agnostic gestures given to the agent.
  \textbf{(c)}~Primitive library: robot-agnostic perception, planning and control exposed as robot tools.
  \textbf{(d)}~Agentic distillation: task-specific skills stay with the task, skills approved for reuse enter the shared handbook, and reusable code extends the primitive library.
  \textbf{(e)}~Code-as-policy: exploration yields a standalone program, which is the policy executed at inference time with no agent in the loop.
  \textbf{(f)}~Cross-embodiment: the benchmark spans 12 arm--hand configurations.}
  \label{fig:framework}
\end{figure*}

\section{Methodology}\label{sec:method}

\ours organizes its coding agents at two levels (\Cref{fig:framework}). At the exploration level, an explorer and its sub-explorers develop a policy for one task in parallel simulation environments, using robot-agnostic primitives and drawing on a physical layer that provides arm and hand facts and a shared vocabulary of object-agnostic gestures. In each round, the explorers write and run a program, then use their observations to revise it. The resulting program is frozen, rehearsed, and evaluated without further calls to the coding agent before the explorers begin the next round from the task’s memory. At the development level, the lead, implementer, and reviewer agents distill each session's findings into task-specific and reusable skills. The team retains task-specific skills with the task, records general skills in the shared handbook, and adds reusable code to the primitive library so that later explorations can draw on both resources. 

\begin{table*}[t]
\centering
\small
\caption{Bench2Dex results over all 26 tasks (50 episodes per category), averaged over tasks. Demos: uses the benchmark's demonstration data. LLM: queried at test time. Task transfer: skills learned on earlier benchmark tasks are reused on new ones. $^\dagger$~Full condition only, with 10 episodes per task at $1\times$ and 3 episodes per task at $10\times$ the standard step budget.}
\label{tab:main}
\setlength{\tabcolsep}{4.5pt}
\resizebox{\textwidth}{!}{%
\begin{tabular}{lccccc cccc cccc}
\toprule
 & & & & & & \multicolumn{4}{c}{SR by category (\%)} & \multicolumn{4}{c}{Overall} \\
\cmidrule(lr){7-10}\cmidrule(lr){11-14}
Method & Type & Demos & LLM & Tactile & Task transfer & None & Equi. & Inv. & Full & SR (\%) & LSCR (\%) & Eff & Score \\
\midrule
ACT & IL & \checkmark & -- & -- & -- & 29.3 & 15.5 & 14.8 & 12.8 & 18.1 & 34.9 & 0.967 & 33.5 \\
Diffusion Policy & IL & \checkmark & -- & -- & -- & 8.9 & 3.0 & 3.2 & 3.4 & 4.6 & 18.3 & 0.865 & 19.0 \\
\midrule
Mora V0 & VLA & \checkmark & -- & -- & -- & 38.8 & 29.5 & 32.5 & 32.1 & 33.2 & 52.3 & 0.974 & 48.2 \\
GR00T N1.7 + tactile & VLA & \checkmark & -- & \checkmark & -- & 44.2 & 14.5 & 30.7 & 29.2 & 29.7 & 48.4 & 0.950 & 44.6 \\
GR00T N1.7 & VLA & \checkmark & -- & -- & -- & 39.4 & 13.2 & 28.5 & 27.9 & 27.2 & 45.5 & 0.940 & 42.1 \\
$\pi_{0.5}$ & VLA & \checkmark & -- & -- & -- & 35.2 & 21.2 & 26.8 & 26.2 & 27.4 & 44.7 & 0.960 & 42.0 \\
GR00T N1.5 + tactile & VLA & \checkmark & -- & \checkmark & -- & 38.5 & 17.2 & 23.3 & 22.8 & 25.5 & 46.5 & 0.946 & 41.9 \\
GR00T N1.5 & VLA & \checkmark & -- & -- & -- & 38.0 & 16.3 & 24.3 & 20.8 & 24.9 & 45.2 & 0.930 & 40.8 \\
\midrule
ME-Dex 1.5 & WAM & \checkmark & -- & \checkmark & -- & 65.3 & 55.8 & 57.2 & 56.1 & 58.6 & 76.3 & \underline{0.979} & 70.5 \\
TouchWAM-preview & WAM & \checkmark & -- & \checkmark & -- & \underline{72.0} & \underline{64.1} & \underline{69.5} & \underline{71.8} & \underline{69.3} & \underline{85.1} & 0.954 & \underline{79.0} \\
UniTacWAM & WAM & \checkmark & -- & \checkmark & -- & 68.5 & 61.3 & 66.0 & 65.9 & 65.4 & 83.5 & \textbf{0.985} & 76.9 \\
WorldScape Policy 2.5-Preview & WAM & \checkmark & -- & -- & -- & 63.0 & 46.8 & 48.0 & 49.5 & 51.8 & 74.0 & 0.978 & 66.4 \\
GigaWorld-Policy-0.6 & WAM & \checkmark & -- & -- & -- & 55.4 & 48.2 & 51.4 & 50.5 & 51.4 & 70.9 & 0.962 & 64.6 \\
Phoenix-MWA & WAM & \checkmark & -- & -- & -- & 54.2 & 38.5 & 44.1 & 45.6 & 45.6 & 65.6 & 0.903 & 59.1 \\
\midrule
GPT-6 Astra (1$\times$, ICL)$^\dagger$ & Agent & \checkmark & \checkmark & -- & -- & -- & -- & -- & 26.2 & -- & -- & -- & -- \\
GPT-6 Astra (10$\times$, ICL)$^\dagger$ & Agent & \checkmark & \checkmark & -- & -- & -- & -- & -- & 61.5 & -- & -- & -- & -- \\
PyRUA-Dex & Agent & -- & -- & \checkmark & -- & 60.8 & 62.1 & 58.0 & 61.5 & 60.6 & 82.3 & 0.859 & 72.9 \\
\textbf{\ours (ours)} & Agent & -- & -- & \checkmark & \checkmark & \textbf{79.5} & \textbf{80.0} & \textbf{82.1} & \textbf{79.8} & \textbf{80.3} & \textbf{91.6} & 0.904 & \textbf{86.4} \\
\bottomrule
\end{tabular}}
\end{table*}

\subsection{Information boundary}\label{sec:boundary}

Both the explorers and their policies observe the current scene through RGB-D images, tactile signals, and proprioception. They receive the task instruction, but must estimate object and camera poses from sensor observations. At the start of each episode, the policy localizes the fixed cameras by registering observed depth to the robot's surface geometry, fits a plane to the table, and estimates object positions and dimensions from the initial view. During exploration, an explorer can additionally query the evaluator for episode success and per-stage progress. The evaluator's code, the episode seed, and the ground-truth layout remain inaccessible. A network-isolated sandbox, an allowlist for tool responses, and static checks on explorer-visible text enforce this boundary.

\subsection{Skill interface: task-specific and general skills}\label{sec:curation}

A task's memory lets explorers build on what earlier sessions have learned. After each session, the lead agent records task-specific skills and the evidence supporting them for use in subsequent exploration. The frozen policy cannot read this memory, so any skill it needs at execution time must be encoded in the program itself.

During skill distillation, the lead agent adds skills selected for cross-task reuse to the shared handbook, while the implementer integrates reusable code into the primitive library. For example, while setting objects down, explorers on one task used finger-joint deflection to detect contact. The implementer incorporated this check into the motion primitive, allowing later tasks on other hands to use a joint-triggered stop on any scheduled motion segment. Each addition requires reviewer approval and must pass a static check. New handbook entries are marked \emph{unverified} until explorers on another task have used them. New code is checked for regressions on previously promoted tasks using their development success as the reference. Explorers receive the general section of the shared handbook and the section specific to their embodiment.

\subsection{Physical layer and object-centric grasps}
\label{sec:layers}

The physical layer provides explorers with embodiment-specific facts and grasp hints, together with a common vocabulary of gestures. Explorers use these resources to develop object-centric grasps suited to each task.

\noindent\textbf{Physical knowledge.} \ours reads the arm's joint limits and kinematic chain directly from its URDF. For the hand, an offline script uses only the URDF, kinematics, and collision meshes to determine which fingers can oppose one another, how far they can spread, and which fingertips the thumb can reach. It also computes aperture ranges for pinch, side, and palm grasps and identifies the surfaces equipped with tactile pads. A fixed program tests candidate grasps on a set of standard items and records which grasps hold which items, when the tactile pads respond, and which joint errors accompany loading or precede slip. These observations serve as grasp hints during exploration. The robot-specific section of the handbook contains both the model-derived facts and the hints from these trials. For a new arm--hand configuration, \ours recomputes the facts from the model and reruns the same trials to obtain the hints.

\noindent\textbf{Object-agnostic gestures.} All hands share three preset postures (\emph{open}, \emph{power}, and \emph{pinch}). The interface maps common finger names (thumb, index, middle, ring, and pinky, where present) to each hand's joints. \emph{Stop on contact} halts finger closure when a specified fingertip pad registers contact or a chosen joint deflects from its commanded position under load. A \emph{fingertip query} returns fingertip positions for a batch of candidate postures without moving the hand. This interface, together with the primitives and shared skills, carries over unchanged across hands.

\noindent\textbf{Object-centric grasps.} The interface leaves grasp design to the explorer, which develops a sequence of postures for the object and its stage of use, from preshaping through closure to squeeze. The explorer can use the hand's physical knowledge to select an opposing finger pair, check candidate postures with fingertip queries, and command the finger joints directly. It also determines how to verify that the hand holds the object. The resulting joint postures and verification thresholds are fixed in the final program. A single object may require different grasps at successive stages or admit alternative grasps at the same stage. For example, the explorer can hook a spatula from below or pinch it at one end.

\begin{figure*}[t]
\centering
\includegraphics[width=\textwidth]{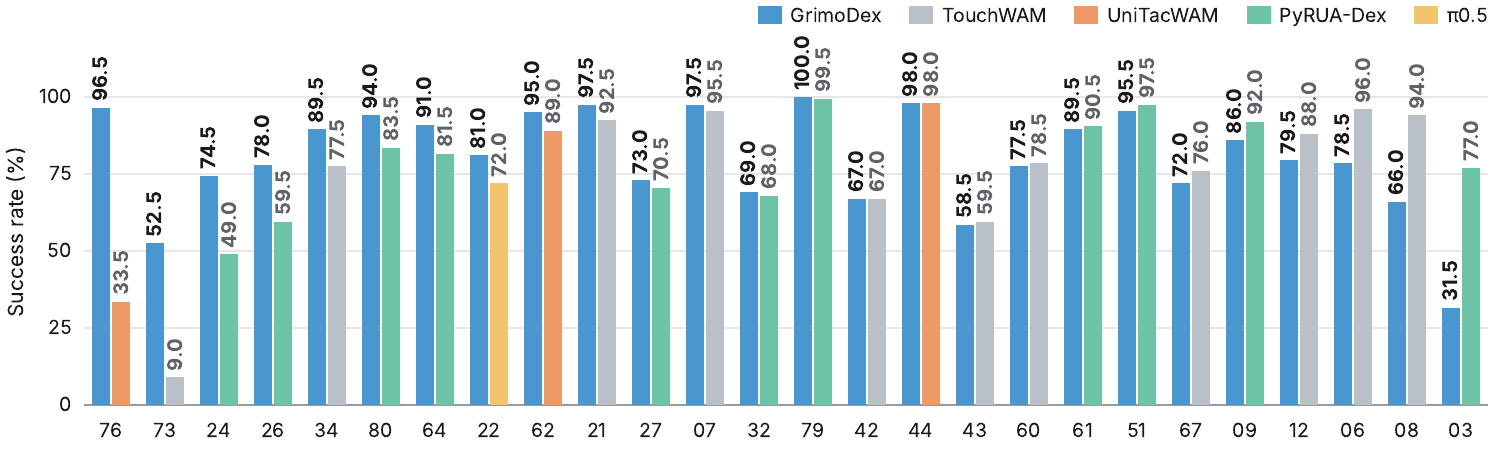}
\caption{Per-task success rate of \ours and the best baseline on each of the 26 tasks.}
\label{fig:per_task}
\end{figure*}

\section{How Far \ours Reaches}
\label{sec:eval}

\subsection{Protocol}
We evaluate \ours on Bench2Dex~\citep{b2dex}, which comprises 26 tasks across 12 arm--hand pairs. Under the official protocol, each task is evaluated on unseen assets over 50 episodes in each of four categories. None is the unperturbed baseline. Equi.\ varies task geometry, including object pose and table height, while Inv.\ varies visual conditions, including appearance and camera pose. Full combines both types of variation. Each episode has a step budget of 1.5 times the expert trajectory length. After development, we freeze each program and run it at test time without further calls to the coding agent.

We report success rate (SR), latched stage completion rate (LSCR), efficiency (Eff), and the aggregate leaderboard score. Our comparison includes all entries, including imitation learning (IL), vision-language-action (VLA), and world-action (WAM) trained on Bench2Dex demonstrations, as well as the agent-based approaches PyRUA-Dex~\citep{pyrua-dex} and GPT-6 Astra~\citep{astra-embodied}.

\noindent\textbf{Model and Cost.} All \ours agents use Claude Code, primarily with Opus 5.5. The explorer sessions behind the 26 tasks used about 12.3 billion tokens (about \$7.6K at API list prices).

\subsection{Overall comparison}
Across all 26 Bench2Dex tasks, \ours achieves the highest overall Score, \accScore{}, followed by TouchWAM-preview at \bestScore{} (\Cref{tab:main}). This 7.4-point lead reflects gains in both task completion and intermediate progress. \ours achieves \accSR\% SR and \accLSCR\% LSCR, compared with 69.3\% and 85.1\% for TouchWAM-preview. On the third component of the Score, success-conditioned efficiency, UniTacWAM ranks first at \bestEffOther{}, compared with \accEff{} for \ours.

Among agent-based methods, PyRUA-Dex offers the closest comparison. Both methods use tactile feedback and execute standalone policies without test-time language model calls. PyRUA-Dex achieves an overall score of 72.9, compared with \accScore{} for \ours. The two frameworks differ in how they retain what exploration learns on Bench2Dex. PyRUA-Dex distills successful trials into a task-specific library, while \ours also makes selected skills and primitives available to later tasks. For example, a contact-stopping skill developed for canned-food arrangement was reused in six subsequent tasks across five hand models (\cref{sec:hypotheses}).

\begin{figure*}[t]
    \centering
    \includegraphics[width=\textwidth]{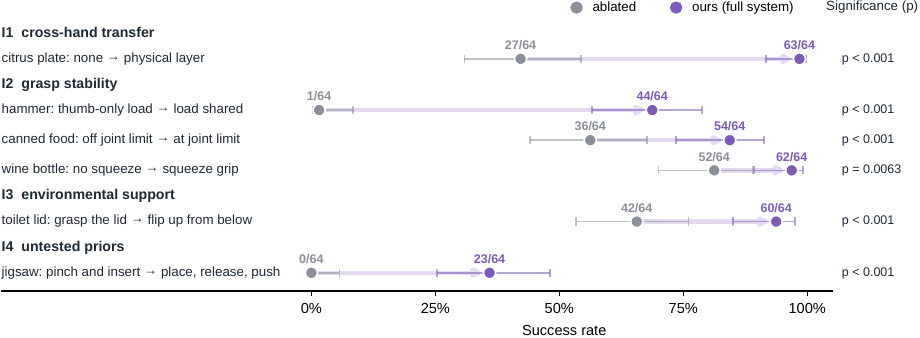}
    \caption{\textbf{Ablations grouped by insight.} Each row compares an ablated variant (grey) with the full system (purple) on the same 64 episodes (four Bench2Dex categories with 16 seeds for each), paired by setting and seed. Points indicate success rates, with successful episode counts shown above. Error bars denote 95\% Wilson confidence intervals. Reported $p$-values are from exact McNemar's tests on paired outcomes. All six comparisons remain statistically significant after Bonferroni correction at a family-wise significance level of $\alpha=0.05$.}
    \label{fig:ablation}
\end{figure*}

\begin{figure*}[t]
    \centering
    \includegraphics[width=\textwidth]{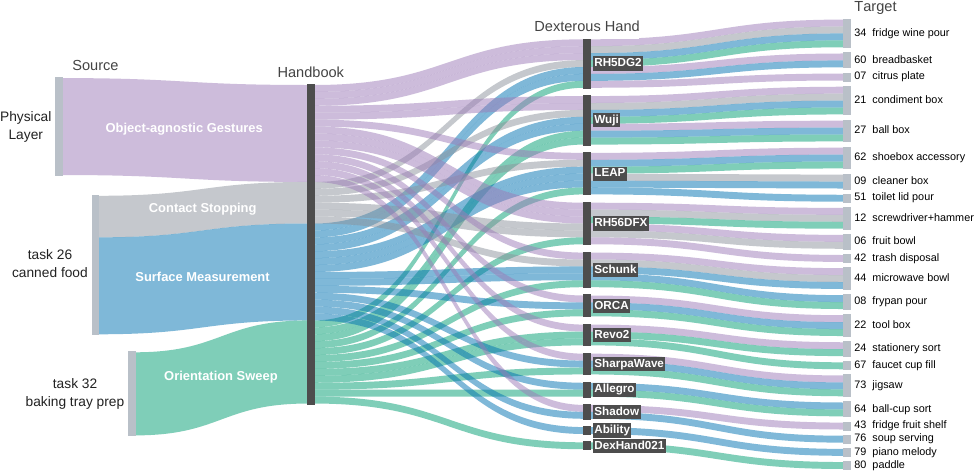}
    \caption{\textbf{Cross-task reuse of knowledge and tooling.} The physical layer supplies object-agnostic gestures (purple). Canned-food arrangement (task~26) contributed two skills, contact stopping (gray) and surface measurement (blue), and baking-tray preparation (task~32) contributed an orientation-sweep tool (green). Each band traces an item through the hand models to the target tasks whose final policies use it. Band width is proportional to the number of policies.}
    \label{fig:h1}
\end{figure*}

\subsection{Per-task results}
\ours ranks first outright on \nLead{} of the 26 tasks and ties for first on \nTie{}. Its largest gains are on soup serving and jigsaw assembly (\Cref{fig:per_task}). On soup serving, \ours succeeds in 96.5\% of episodes, compared with 33.5\% for the best baseline. On jigsaw assembly, the corresponding rates are 52.5\% and 9.0\%. On five of the ten tasks where \ours trails, the gap is at most four percentage points. The largest deficits are on wine-glass balancing (31.5\% vs.\ 77.0\%) and frying-pan pouring (66.0\% vs.\ 94.0\%). In wine-glass balancing, failures occur when placing the third glass or keeping all three in place. In frying-pan pouring, they concentrate in the second pour.

\subsection{Robustness to perturbations}
Across all 26 tasks, mean SR for \ours changes little between the unperturbed and Full conditions, from 79.5\% to 79.8\%. It reaches 80.0\% under geometric perturbations (Equi.) and 82.1\% under visual perturbations (Inv.). Across the 14 trained baselines, SR drops by an average of \trainedDropEqui{} percentage points from None to Equi.\ and \trainedDrop{} points from None to Full. PyRUA-Dex also shows relatively little variation, with SR ranging from 58.0\% to 62.1\%. Estimating the scene anew in each episode may help explain this pattern in the two program-based methods. 

\section{What Determines the Reach?}
\label{sec:hypotheses}

To understand why \ours succeeds on some tasks and struggles on others, we trace the trials and policy revisions behind the results in \Cref{sec:eval}. From these records, we distill four insights and examine them through targeted ablations that remove a source of knowledge or change a manipulation strategy (\Cref{fig:ablation}).

\noindent\textbf{Statistical analysis.}
For each ablation, we evaluate both variants on the same 64 development episodes, with 16 seeds in each of the four Bench2Dex categories. Episodes are paired by setting and seed so that both variants start from the same initial scene. We report success rates with 95\% Wilson confidence intervals~\citep{brown2001interval} and assess differences using a two-sided exact McNemar test~\citep{fay2021confidence}.

Let $n_{10}$ and $n_{01}$ denote the numbers of episodes in which only the full system or only the ablated variant succeeds, respectively. Under the null hypothesis of equal success probabilities, either outcome is equally likely among the discordant pairs. The exact two-sided $p$-value is
\begin{equation}
\begin{aligned}
    n &= n_{10} + n_{01}, \quad m = \min(n_{10}, n_{01}), \\
    p &= \min\left\{1,\; 2\sum_{k=0}^{m}\binom{n}{k}\left(\frac{1}{2}\right)^n\right\}.
\end{aligned}
\label{eq:mcnemar}
\end{equation}
We set the significance level at $\alpha=0.05$ and apply a Bonferroni correction across the six ablations, yielding a per-comparison threshold of $0.05/6\approx0.0083$. All six comparisons remain statistically significant after correction.

\noindent\textbf{Insight 1: What transfers across hands is knowledge and tooling.}
\Cref{fig:h1} illustrates four representative examples of cross-task reuse drawn from the development records. Object-agnostic gestures supplied by the physical layer appear in 14 tasks across nine hand models. Exploration also produces skills and tools that carry over to other hands. In canned-food arrangement, the explorers used finger-joint deflection to detect contact when setting an object down. This contact-stopping skill was later used in six tasks across five hand models. A second skill from the same task used measurements to decide when to proceed to the next step. An orientation-sweep tool developed for baking-tray preparation was later used in tasks as different as shoebox packing and jigsaw assembly. Together, these two skills and one tool were reused in 19 tasks across all 12 hand models.

When the hand changes, \ours{} retains the same robot-agnostic primitives and object-agnostic gesture vocabulary while updating its physical knowledge based on the new hand's model. To examine the contribution of this embodiment-specific knowledge, we ablated the physical layer on the citrus-plate task (\Cref{fig:ablation}, I1). Success fell from 63 of 64 trials with the physical layer to 27 of 64 without it ($p<0.001$). Supplying information about the hand, including which fingers can oppose one another and how far they open, can thus help guide exploration. Although object-agnostic gestures were widely reused across embodiments, we found no instance of an object-centric grasp developed for one hand being reused on another.

\noindent\textbf{Insight 2: Grasp stability depends on how the hand bears the load, and grasp verification can draw on both touch and knowledge of the hand.}
PyRUA-Dex identifies sustained contact as a challenge for programmatic policies~\citep{pyrua-dex}. \ours{} encountered a similar difficulty during exploration of the hammer task, where the same hook grasp under position control sometimes failed during or just after a strike. The handle contacted the hand outside its fingertip pads, so we inferred load sharing from joint deflections. In one development evaluation, the hammer slipped in 9 of 11 grips classified as thumb-loaded, compared with 1 of 8 in which the hooked ring finger shared the load. \ours{} subsequently adjusted the thumb's pre-shape to avoid loading the thumb alone. In the ablation comparison, the policy succeeded in only 1 of 64 trials when the thumb bore the load alone, compared with 44 of 64 when the load was shared ($p<0.001$).

The hand can also exploit its own mechanical constraints to support a load. In canned-food arrangement, the explorer used two fingers as rigid supports, pressing each can against them with the thumb. Both supporting fingers were at their abduction limits. Moving them just $2.8^\circ$ away from these limits reduced success from 54 to 36 of 64 trials ($p<0.001$), suggesting that the joint limits contributed to grasp stability. Grip closure also mattered. On the wine-bottle task, removing the squeeze reduced success from 62 to 52 of 64 trials ($p=0.0063$).

Grasp verification can draw on both tactile feedback and knowledge of how the hand should hold the object. In the jigsaw task, the intended grasp pinched the piece between the thumb and the ring and little fingers, with the latter fingertips placed below the top face of the piece so that they would close on its side. The policy checked the corresponding tactile pads to confirm that these fingers had made contact. Even this pattern of contact was ambiguous, since a fingertip pressing on top of the piece could still activate its pad. The policy therefore used the hand's kinematics to compute where the ring and little fingertips actually were, and rejected the grasp if they ended noticeably higher than planned. Together, the two checks tied verification to the intended grasp, accounting for both which fingers made contact and where they closed.

\begin{figure*}[t]
  \centering
  \includegraphics[width=\textwidth]{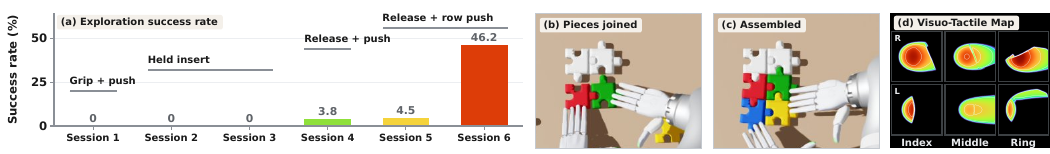}
  \caption{Jigsaw assembly. (a) Exploration success rate per session, with the strategy each session used. (b) Emerged Strategy: Two pieces joined into a row before push. (c) Assembled. (d) Visuo-tactile maps from both hands' fingertips during a push.}
  \label{fig:h4}
\end{figure*}

\noindent\textbf{Insight 3: Environmental contact reduces reliance on a secure grasp.}

In more than half of the 26 tasks, the explorers exploit surfaces and fixtures to support or guide objects that the hand would otherwise have to control on its own. In the toilet-lid task, the hinge constrains the lid to rotate about a fixed axis. The hand can therefore open it by pushing upward from below, without maintaining a grasp throughout the motion. In a direct comparison (\Cref{fig:ablation}, I3), flipping the lid from below succeeded in 60 of 64 trials, compared with 42 of 64 when the policy grasped the lid ($p<0.001$).

Similar strategies emerged in tasks involving freely moving objects. To stand a bottle upright in trash disposal, the policy pinched the cap and rotated the bottle about its bottom edge while the table supported its weight. In fruit-bowl and condiment-box loading, the policies first pushed objects toward the center of the table to make them easier to grasp. These strategies reduce the demands on the hand by exploiting constraints already present in the workspace.

\noindent\textbf{Insight 4: Exploration can stall on untested priors.}
Early in jigsaw assembly, the explorer estimated from images that a tab was wider than its mating opening, making insertion from above appear more promising than sliding the tab in from the side. The first three sessions explored both lateral pushing and insertion from above, but in both cases the hand kept the piece pinched (\Cref{fig:h4}a). The four lateral attempts we inspected all dragged the piece while holding it, leaving open whether it could slide into place after release. Across these sessions, the explorers used roughly 600 million tokens over about 250 attempts without completing the task.

A brief hint drawn from a public demonstration video suggested releasing the piece onto the table and pushing it with the fingertips. Development success reached 3.8\% in session~4. Further exploration revealed that a single push could seat a piece along one seam but could not engage two perpendicular seams at once. The explorer changed the assembly order, first joining two pieces into a row (\Cref{fig:h4}b), then sliding the row into place along parallel seams to complete the puzzle (\Cref{fig:h4}c). The visuo-tactile maps in \Cref{fig:h4}d show the distribution of fingertip contacts across both hands during pushing. With this row-pushing strategy, development success rose from 4.5\% in session~5 to 46.2\% in session~6.

To assess the consequence of the initial assumption, we compared the two manipulation strategies directly (\Cref{fig:ablation}, I4). Keeping the piece pinched during insertion yielded no successes in 64 trials, whereas placing, releasing, and pushing the piece succeeded in 23 of 64 trials ($p<0.001$). In the benchmark evaluation, the final policy achieved 52.5\% SR, compared with 9.0\% for the best baseline.

\section{Conclusion} \label{sec:conclusion}

In this work, we asked how far RUA can reach in cross-embodiment dexterous manipulation and what determines that reach. We presented \ours{}, a physically grounded RUA framework that guides exploration with physical knowledge of the robotic arm and dexterous hand and leverages tactile feedback to refine policies. On Bench2Dex, \ours{} achieves a state-of-the-art aggregate score of \accScore{} and a success rate of \accSR\% across 26 tasks and 12 arm--hand configurations. Following the CaP paradigm, its policies run without demonstrations or language model calls at test time and maintain nearly constant success rates across perturbation conditions under which trained policies degrade on average.

By tracing the trials and revisions that shaped these policies, we identified four insights into what enables and limits RUA in dexterous manipulation. Knowledge and tooling transfer more readily across hands than object-centric grasps. Under position control, grasp stability depends on how the hand bears the load, and tactile feedback combined with knowledge of the hand can help verify the intended grasp. Beyond the hand itself, environmental contact can reduce reliance on a secure grasp by allowing surfaces and fixtures to support or constrain object motion. Finally, exploration can stall on an untested prior, yet a brief hint can redirect the search and lead the agent to discover strategies beyond the hint itself. Targeted ablations further support these insights, consistently yielding statistically significant reductions in success rate.

In future work, we will evaluate \ours{} on real-world dexterous manipulation tasks to further validate these findings. At this early stage of RUA research, we hope these insights guide efforts to scale dexterous manipulation across embodiments and tasks with fewer human demonstrations. The resulting programs may in turn generate demonstrations for cross-embodiment policy learning.

\bibliographystyle{assets/plainnat}
\bibliography{refs}


\end{document}